\documentclass[11pt]{article}
\usepackage[a4paper,left=3.1cm,right=3.1cm,top=2.4cm,bottom=2.4cm]{geometry}
\usepackage[T1]{fontenc}
\usepackage{lmodern,microtype}
\usepackage{amsmath,booktabs,tabularx,array,threeparttable,graphicx}
\usepackage[section]{placeins}
\usepackage{flafter}
\usepackage[numbers,sort&compress]{natbib}
\usepackage{xcolor}
\usepackage{xurl}
\usepackage[colorlinks=true,linkcolor=black,citecolor=black,urlcolor=blue]{hyperref}
\newcommand{\paperTitle}{CogLLM: Predicting Human Reading Behavior Across Studies with Group-Level Reliability Ceilings}
\hypersetup{pdftitle={\paperTitle},pdfauthor={Jhen-Ke Lin}}
\newcommand{\doi}[1]{\href{https://doi.org/#1}{\nolinkurl{https://doi.org/#1}}}
\usepackage{titlesec}
\usepackage[labelsep=quad,font=small,labelfont=bf]{caption}
\usepackage[theme=blue]{pubviz}
\titleformat{\section}{\sffamily\large\bfseries}{\thesection}{0.8em}{}
\titleformat{\subsection}{\sffamily\normalsize\bfseries}{\thesubsection}{0.8em}{}
\renewcommand{\arraystretch}{1.18}
\newcolumntype{Y}{>{\raggedright\arraybackslash}X}
\newcolumntype{L}[1]{>{\raggedright\arraybackslash}p{#1}}

\title{\sffamily\bfseries \paperTitle}
\author{Jhen-Ke Lin\\National Yang Ming Chiao Tung University}
\date{}

\begin{document}
\maketitle

\begin{abstract}
Reading studies measure responses such as marking hard words, slowing down and reporting contradictions. We train CogLLM to predict group responses on 62 measures from 24 sources, preserving each response format and the text readers could see when they responded. To interpret each score, we estimate how closely average responses to the same material would agree across groups of readers. In matched comparisons on the development split, adding CogLLM's learned projection to lexical and surprisal predictors raised mean Pearson correlation from 0.510 to 0.726 across 12 high-agreement measures. On 13 high-agreement measures, CogLLM reached an average of 75\% of the estimated attainable Pearson correlation. Two keypress readback measures correlated at 0.856--0.961 overall and at $-0.020$ to 0.071 on differences between matched text versions. In an independent sentence-reading study, the error advantage over predicting zero interaction between the text edits was uncertain.
\end{abstract}

%======================================================================
\section{Introduction}
\label{sec:intro}

A reading study might ask people to mark difficult words, time how long they spend on each sentence, or record when they first report a contradiction. Each study gives a different view of reading. Can one model predict these different group responses? How should we judge the predictions when two groups of readers may respond differently to the same text?

CogLLM learns 62 types of response from 24 sources in one model. It predicts each response on the scale the study used and from the text visible at the time of the response. We evaluate each prediction against the reliability of the group average, which measures how closely averages from different reader groups would agree on the same material. Individual readers can disagree and still produce similar averages across groups. The reliability estimate puts prediction scores in the context of the variation due to which readers took part.

In the matched development comparison, adding CogLLM's projection to lexical and surprisal predictors improved average correlation on 12 high-agreement measures (Table~\ref{tab:matched-baselines}). Text-version comparisons give a more demanding test. The model followed average keypress readback responses across positions, and correlations between its predicted and observed changes across matched text versions were close to zero (Table~\ref{tab:versions}). We also test which predictions transfer to other studies and how well they recover changes caused by text edits (Section~\ref{sec:holdouts}).

%======================================================================
\section{Related Work}
\label{sec:related}

\paragraph{Predicting reading with language models.}
Reading times tend to increase with surprisal, the negative log probability of a word in context~\citep{wilcox2020predictive,shain2024logarithmic}. Next-word prediction quality can help explain how well a model predicts reading times, and that relationship varies across model architectures and sizes~\citep{wilcox2020predictive,oh2023surprisal}. Other work predicts eye-tracking measures from language models, including a four-language study~\citep{hollenstein2021multilingual} and an English shared task~\citep{hollenstein2021cmcl}. Most of this work looks at one thing at a time, such as how long a word is read. We learn many kinds of reactions at once, and each one keeps the form its study used.

\paragraph{Language models in place of people.}
Some recent work lets a language model stand in for people in experiments. \citet{binz2025centaur} trained Centaur on trial-by-trial choices from Psych-101, which covers 160 psychology experiments, and evaluated it on held-out participants and tasks. Centaur often predicted choices better than task-specific models. Its experiments measured choices, while our sources cover responses during and after reading. Other work lets language models write people's answers, to repeat old experiments~\citep{aher2023simulate} or to match how different groups answer~\citep{argyle2023outofone}. We predict the responses on their measured scales and compare the forecasts with data from readers.

\paragraph{Readability and hard words.}
There are many ways to judge how hard a text is~\citep{martinc2021readability}. Teachers compared passages for ease in a large readability corpus~\citep{crossley2023}, and there are contests on finding hard words~\citep{yimam2018cwi,shardlow2021}. Most of this work treats people's ratings as one right answer. \citet{brunato2018difficult} asked how much people agree on how hard a sentence is. \citet{sarti2021looks} found that what readers say is hard and what slows their eyes are not the same. We see this too. What one study calls hard is not always what another study calls hard.

\paragraph{When people disagree.}
When people disagree, it is not just noise. It can tell us something, and it should shape how we gather data, build models and test them~\citep{plank2022problem,uma2021disagreement}. Even with a hundred people for each item, models often fail to match how their answers spread, most of all where people disagree~\citep{nie2020chaosnli}. Brain research has a common answer to this. It compares each score with the best score any model could reach, given the noise in the data~\citep{lagecastellanos2019noiseceiling}. Seen this way, the best language models already come close to that best score on some brain and behavior data~\citep{schrimpf2021neural}. We bring the same idea to reading. For each reaction, we estimate how closely different reader groups' averages would agree on the same material. This gives us an estimate of the attainable correlation.

\paragraph{Learning from people's signals, and from many tasks at once.}
Where people's eyes go has been used to help language models with other jobs. It has helped them make sentences shorter~\citep{klerke2016compression}, choose what to pay attention to~\citep{barrett2018sequence} and judge how hard a text is~\citep{gonzalezgarduno2018readability}. But a wide test found that this helps with some jobs and not with others~\citep{hollenstein2019advancing}. We find the same. Work on learning many tasks at once warns that tasks can get in each other's way~\citep{zhang2022mtlsurvey}. It shows ways to decide how much each task should count~\citep{kendall2018uncertainty,chen2018gradnorm}, and what to do when two tasks pull in opposite directions~\citep{yu2020pcgrad}. For us, the small cost of learning together came mostly from how little each study counted (Section~\ref{sec:joint}). We have not tested whether studies also pull against each other.

\paragraph{Middle layers.}
A language model is built in layers, one on top of another. Each layer holds something different. In one well-known model, the lower layers know what kind of word each word is. The next ones know how the sentence is put together, and the higher ones know what it means~\citep{tenney2019bert}. Simple tests show that the middle layers often help more with a new job than the last one does~\citep{liu2019linguistic,skean2025layer}. We find this too. Our model does better when it reads four layers than when it reads only the last. We also test low-rank adaptation of the language model~\citep{hu2022lora} and a text-prefix adaptation of a self-supervised representation learning method~\citep{balestriero2025lejepa}.

As far as we know, no one has yet taught one model from so many kinds of reading studies, with each reaction learned in the way it was first written down. That is what we do here.

%======================================================================
\section{Data}
\label{sec:data}

\subsection{Choosing the studies}

We started from 56 reading data sets that anyone can download, and chose the ones we could learn from. Each one had to pass four tests.

\begin{enumerate}
  \item \textbf{It records what readers did, not notes about the text.} We want what readers did while or after reading: marking hard words, rating, pressing keys, looking back, answering questions. Notes that experts wrote about a text, such as which passage gives the evidence or what a word refers to, can only help on the side.
  \item \textbf{We can rebuild the text the reader saw.} We must know how far each reader had read when they reacted. Some studies did not keep their texts. In others, we cannot find where each reader was. We cannot use those.
  \item \textbf{It tells us how many readers did what.} Say ten people read a word and four of them marked it as hard. We need both numbers, the ten and the four. An average printed in a paper is not enough. A few studies give only averages, and we keep those as they are.
  \item \textbf{Its texts can be grouped.} A study may give readers two versions of one story. Both versions go into one family, and we never pull a family apart. That way the model cannot learn a story in one form and then be tested on it in another.
\end{enumerate}

We train on 24 studies, with 62 kinds of reaction between them (Table~\ref{tab:sources}). Most of their readers read English, and the rest read German, Dutch, Czech, Turkish or Chinese. Some readers marked hard words. Some said how hard a sentence was. Others answered questions about what they read.

We reconstructed Frick's first-report paths from the original study workbook and verified the paths and material-family assignments against both prepared sets of observations used in the analysis.

We held out three material groups for the four original external tests. The two SAP tests use the same syntactically ambiguous sentences, measured with self-paced reading~\citep{huang2024sap} and eye tracking~\citep{timkey2026eye}. Anglin et al. measured belief after successive pieces of scientific evidence~\citep{anglin2025belief}. The Traditional Chinese MECO extension measured comprehension after reading~\citep{pan2026meco}.

\begin{table}[htbp]
\centering\small
\caption{The 24 training sources, grouped by the kind of reaction.}
\label{tab:sources}
\begin{tabularx}{\linewidth}{@{}L{2.65cm}YL{5.25cm}@{}}
\toprule
Kind of reaction & Sources & What readers did \\
\midrule
Word difficulty & CWI~\citep{yimam2017}, CompLex~\citep{shardlow2021} & Marked words they found hard (native and non-native groups); rated given words \\
Sentence and text difficulty & PLABA-EVAL~\citep{bian2026}, \mbox{TextComplexityDE}~\citep{naderi2019}, Yadav~\citep{yadav2025}, Kerwer~\citep{kerwer2021}, \mbox{StudentAnnotations}~\citep{thome2025}, CLEAR~\citep{crossley2023} & Rated difficulty, understanding or confusion. Teachers picked the easier of two texts. \\
Does it make sense & Frick~\citep{frick2026}, Currie~\citep{currie2021}, Blott~\citep{blott2021,blott2023}, AmbiStory~\citep{gehring2025}, SCARECROW~\citep{dou2022} & Reported and timed contradictions. Judged a text's consistency, whether an ending made sense or whether a story fit a word sense. Marked errors after reading. \\
Looking back & First readback studies~\citep{paape2022conscious,paape2022reanalysis}, earlier-context study~\citep{paape2026} & First backward keypress in bidirectional self-paced reading \\
Answering questions & OneStop~\citep{berzak2020,berzak2025} (with rereading), RACE items with STARC responses~\citep{lai2017,berzak2020}, Turkish~\citep{karasekreter2026}, Czech~\citep{cehakova2023} & Answered questions after reading \\
Reference and continuation & Zhan~\citep{zhan2020} & Which character they mentioned again when continuing a story \\
Changing a judgment & Rodger~\citep{rodger2026}, Qiao~\citep{qiao2025}, Oliver~\citep{oliver2019} & Ratings before and after reading; judgments as evidence came in step by step; times to recall and confirm words \\
\bottomrule
\end{tabularx}
\end{table}

%======================================================================
\subsection{How the studies differ}
\label{sec:analysis}

All 24 studies have a fair amount of data, but it is not the same kind of data. They differ in two ways.

\textbf{First, the records look different.} One study looks at a word, another at a sentence, another at a whole text. One asks yes or no, one asks for a rating from one to five, one times the reader. In some, the reader picks an answer. In others, we only know the sentence where the reader first saw a problem. Some parts were seen by one reader, others by more than a hundred. Some studies give only the average for each item, while others keep every answer.

\textbf{Second, the studies measure different things.} Some ask how hard a text is. Some ask whether a sentence fits the story. Some ask whether the reader understood, and some follow the eyes. Even studies of difficulty differ. Some ask readers how hard a text felt, while others ask teachers to compare two texts. The sources generally use different materials, which limits comparisons that hold the text fixed. We excluded sentences shared by StudentAnnotations and TextComplexityDE.

\subsection{How much readers agree}
\label{sec:agreement}

Below both of these lies a deeper problem: readers do not fully agree. Ask ten people whether a word is hard, and some will say yes while others say no. And some questions split people more than others. We call each thing a reader saw a \textbf{unit}. It may be a word in a story, or one version of a story. For each kind of reaction, we work out two things.

\begin{itemize}
  \item \textbf{Reader agreement.} Agreement asks a simple question. When people react to a unit, how much of what they do comes from the unit itself? Say five people read the same sentence and each say how hard it is. If they all give the same answer, it all comes from the sentence, and agreement is 1. If the sentence makes no difference, agreement is 0. To work it out, we take how far the units differ, and divide it by that plus how far people differ on the same unit.
  \begin{equation}
    \text{agreement} = \frac{\sigma_u^2}{\sigma_u^2+\sigma_r^2}
  \end{equation}
  \item \textbf{Reliability.} Now take the average over all the people who read a unit. If we asked a new group of people, would we get the same average? Reliability tells us. It goes from 0 to 1. It gets higher as more people read each unit, because chance evens out. To find it, we see how far the averages differ, take away what chance alone would give, and divide by the whole.
\end{itemize}

We estimate the variance components by the method of moments in an unbalanced one-way layout. Each unit supplies a response count, mean, and within-unit variance. For reliability, we give unit means equal weight and subtract the average sampling variance $s_i^2/n_i$ from the observed variance across unit means. We code ordered responses by category index and unordered responses with one indicator per category. For a first-report hazard, the denominator at each sentence includes readers who have yet to report. A published standard error supplies its square as the sampling variance.

Readers agree much more on some things than on others. Ask people how hard a sentence is, and the sentence decides about half of what they say. Ask them a question about a text, and the text decides less than a tenth of whether they get it right. The rest depends on the reader. The number of readers matters too. With many readers, even a weak signal gives an average you can trust. With only three readers, almost half of what we see is chance. Table~\ref{tab:tiers} lists them all.

Then we put each kind of reaction into one of four tiers, by these two numbers. The rules were set before model evaluation. A source can appear in several tiers. Endpoints with one answer per unit or only published averages remain outside the tiers. Reader count varies widely, from about 55 per version in Kerwer to three per sentence in PLABA-EVAL. We use the first two tiers to judge prediction quality and all four for training.

\begin{table}[htbp]
\centering\small
\caption{Response types by agreement and reliability tier. Example values give reader agreement and group-mean reliability, in that order.}
\label{tab:tiers}
\begin{tabularx}{\linewidth}{@{}L{2.1cm}L{3.6cm}rrY@{}}
\toprule
Tier & Rule & Kinds & Sources & Example \\
\midrule
Readers agree & agreement $\ge 0.25$ and reliability $\ge 0.80$ & 15 & 11 & Yadav sentence difficulty (0.55, 0.91); Frick first report of a clash (0.35, 0.95); CWI hard-word marking (0.34, 0.87) \\
Clean average & reliability $\ge 0.75$ & 17 & 9 & Kerwer confusion after reading an abstract (0.18, 0.92) \\
Half noise & reliability 0.50 to 0.75 & 8 & 5 & PLABA-EVAL sentence ease (0.29, 0.55) \\
Mostly noise & reliability $< 0.50$ & 18 & 8 & Turkish correct answers after reading (0.08, 0.38) \\
Cannot estimate & one value per unit, or averages only & 4 & 4 & CompLex, RACE, OneStopQA \\
\bottomrule
\end{tabularx}
\end{table}

A consistent average across stories can coexist with a weak version contrast. In Currie's consistency judgments, reliability was 0.93 between texts and 0.04 between versions of the same text. Readers gave some stories higher ratings across reader groups. Their judgments changed little between versions of the same story.

The standardized training packet groups responses and omits reader identifiers. We treat responses as exchangeable within each unit and use reader-level records, where available, to check that estimate by repeatedly splitting readers into halves. Reader-level checks preserve each reader's responses across units. The audit reports endpoint coverage and results for matched version differences (Section~\ref{sec:reliability-audit}).

%======================================================================
\section{Method}
\label{sec:method}

\subsection{Learning each reaction where it was recorded}

The main idea is simple. \textbf{Each reaction is learned at the place where the reader reacted, and against what readers really did.} So for each kind of reaction, we write down the text and how much of it the reader could see. We also write down the scale, how many readers there were and which family the text belongs to. We call the place where a reader reacts a \textbf{reading stop}. It might be the end of a word, or the end of a sentence. At each stop, the model may only use the text up to that point, just like the reader.

Each kind of reaction needs its own way of giving chances, and Table~\ref{tab:likelihood} lists them. Here is one example. In one study, people read a story one sentence at a time. When a sentence did not fit the story so far, they pressed a key. Some pressed early, some late, and some never pressed at all. So at each sentence $t$, the model gives the chance $h_t$ that someone who has not pressed yet will press now. From these chances we get two more: the chance that someone first presses at a given sentence, and the chance that they never press.
\begin{equation}
  P(T=t) = h_t \prod_{s<t} (1-h_s), \qquad P(\text{never}) = \prod_{s} (1-h_s).
\end{equation}
The model then learns from what the readers did: how many first pressed at each sentence, and how many never pressed.

\begin{table}[htbp]
\centering\small
\caption{Forms of reaction and the chance model used for each.}
\label{tab:likelihood}
\begin{tabularx}{\linewidth}{@{}p{4cm}Yp{4.6cm}@{}}
\toprule
Form of reaction & Example & Chance model \\
\midrule
Yes or no, one of several, right or wrong & Marking hard words; answering multiple-choice questions & Binary or categorical \\
Ordered rating & Five-point difficulty rating & Ordinal logistic \\
Continuous value & Reading time (log) & Normal \\
First time an event happens & Sentence where a clash is first reported & Chance at each sentence, and chance it has not happened yet \\
Paired ratings before and after reading & Change in support for a policy & Joint normal for the two ratings \\
Average and standard error only & Text ease scores & Normal with known error \\
\bottomrule
\end{tabularx}
\end{table}

In some studies, people saw the whole passage before they reacted. In one study of hard words, for example, people read the whole paragraph first and only then marked the words they found hard. So for this reaction, the model also reads to the end of the paragraph. For every kind of reaction, we check that the model sees just what the reader saw, no more and no less.

\subsection{Splitting the data}

We split the data by family, so all versions of a story stay together. That way the model is never tested on a story it has already seen. The model learns from the first part, the \textbf{training set}. A second part, the \textbf{validation set}, tells us when to stop and which settings to keep. A third part, the \textbf{development set}, was set aside when we prepared the data, and it stays shut until training is over. Most of our results come from it. Section~\ref{sec:holdouts} reports the original external tests and a follow-up test of reading-time effects.

\subsection{Weighting the data}

We do not throw out answers that readers disagree on. Instead, how much they agree decides how much the answers count, and what we use them for. Every study counts the same in all, so that big studies do not crowd out small ones. Inside a study, answers count more when their average can be trusted more. Only the first two tiers decide whether the model works. The last two still help to teach it. But a low score there is no failure, since the readers themselves do not agree.

Why keep answers that people do not agree on? They cannot tell us if we got it right. But there may still be something in them worth learning. In the end, it did not matter much how much they counted (Section~\ref{sec:ablation}). So keeping them mostly changes how we read the results.

\subsection{Backbone}
\label{sec:model}

We compared three small backbones before training CogLLM: Qwen3.5-2B, LFM3-1.7B-Base and Gemma~4~E2B. Qwen performed best at finding hard words and tied for best at predicting how well readers understood a sentence. We keep its weights fixed. It reads the training text in about half an hour on one L4 GPU, and the fitted model runs on an ordinary computer.

The language model reads each text once, from left to right. What it holds at a word depends only on the words before it. A reader at that word does not know what comes next either, and neither does the model.

\subsection{The reader model}

\begin{figure}[htbp]
\centering
\includegraphics[width=\linewidth]{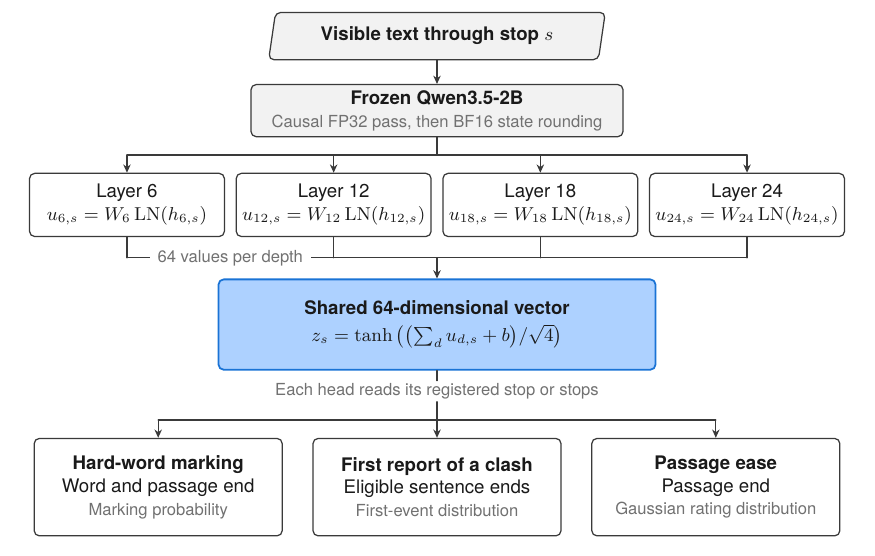}
\caption{\textbf{One shared projection serves several response types.} The frozen backbone supplies four states at the study's reading stop. The heads shown illustrate the response formats.}
\label{fig:architecture}
\end{figure}

CogLLM uses a frozen Qwen3.5-2B backbone. At each reading stop, it reads layers 6, 12, 18 and 24 (Figure~\ref{fig:architecture}). The \textbf{projection} normalizes and maps the four states, combines them and applies a tanh to produce the 64-value \textbf{shared vector}. A small \textbf{head} for each response predicts it on its original scale. Table~\ref{tab:settings} lists the fit settings.

\begin{table}[htbp]
\centering\small
\caption{Data, fitting and evaluation settings for CogLLM.}
\label{tab:settings}
\begin{tabularx}{\linewidth}{@{}L{3.35cm}Y@{}}
\toprule
Item & Setting \\
\midrule
Catalog & 56 data sets (46 papers, 14 resources), 24 training sources, 3 original test material sets \\
Initial split-half check & 46 of 51 within 0.05, median absolute difference 0.012 \\
Validation split & One fifth of families by name hash, for endpoints with $\geq 5$ fitting-pool families \\
Source weights & Training reliability (floor 0.1), median for missing values, mean-one normalization \\
Backbone & Frozen Qwen3.5-2B~\citep{qwen35}, 2,598,224 tokens in about 27 min on one L4 \\
Projection and heads & Layers 6, 12, 18, 24, shared width 64, 541,999 trainable parameters \\
Optimizer & AdamW, learning rate 0.001, weight decay 1 (projection) / 4 (heads) \\
Dropout and batch & 0.5 (input), 0.6 (shared vector), 128 rows per endpoint per step \\
Early stopping & Patience 1,000 steps, lowest validation loss among 12 settings \\
Counting rule & $\geq 4$ development families and $\geq 8$ units per endpoint \\
Comparisons & 2,000 paired family-bootstrap draws, 95\% intervals, seeds 1729 and 2718 \\
\bottomrule
\end{tabularx}
\end{table}

\subsection{Training}

We selected the optimizer settings and stopping step by validation loss. In the regularization pilot, weaker regularization let the loss rise around step 200, including an increase of 0.48 nats per OneStopQA response from step 200 to 700. The selected settings shifted the best pilot checkpoints to steps 1,100--1,200. We used step 1,700 for CogLLM.

\subsection{Evaluation}
\label{sec:eval}

Let $R$ be the reliability of the observed unit means. Under additive mean-zero sampling error independent of the true means and model forecasts, a predictor of the true means would correlate with the observed means at $\sqrt{R}$. We use that quantity as the estimated \textbf{attainable correlation} and report
\begin{equation}
  \text{share reached} = \frac{\text{correlation}}{\text{reachable correlation}} = \frac{r}{\sqrt{R}},
\end{equation}
where $r$ is Pearson's correlation between the model forecasts and the observed group means, with one vote per development unit within an endpoint. A value of 1 reaches the estimated reference, and 0 indicates zero sample linear association. Finite-sample estimates can be negative or exceed 1. Pearson's $r$ is unchanged by positive affine rescaling of predictions. We therefore assess effect magnitudes in the original response units and assess predicted distributions by held-out negative log likelihood, measured in nats per response within each endpoint. Lower negative log likelihood indicates a better forecast.

We train each version of the model twice, each time from a different random start. That shows how much the result moves by chance alone. To compare two models, we draw the test families again and again at random, and watch how much the difference between the models moves.

%======================================================================
\section{Results}
\label{sec:results}

\subsection{Development set}

\begin{figure}[htbp]
\centering
\includegraphics[width=\linewidth]{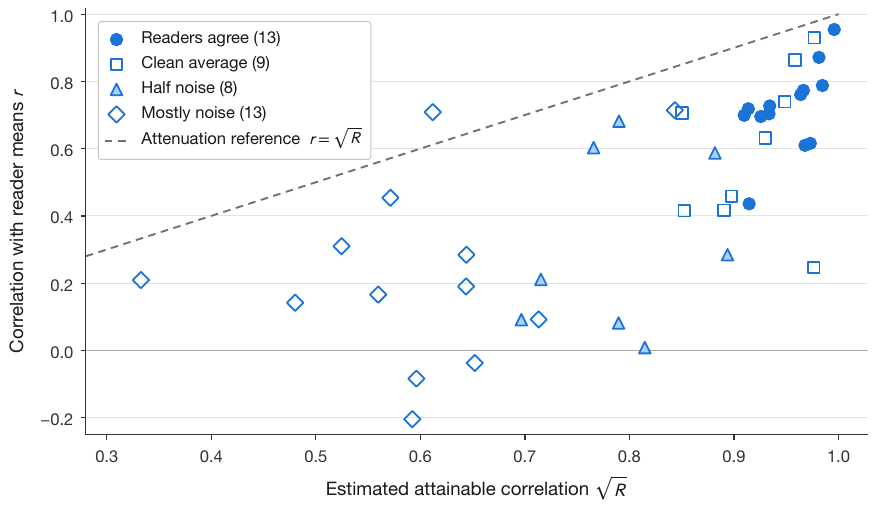}
\caption{\textbf{Most endpoints fall below their estimated attainable correlation.} Each point represents one of 43 development endpoints for CogLLM (seed 2718). The diagonal is $r=\sqrt{R}$. Per-endpoint intervals are omitted for clarity.}
\label{fig:ceiling}
\end{figure}

The model reaches a mean share of 0.755 on the 13 eligible high-agreement endpoints. The mean declines in the lower tiers, which also have a different mix of prediction tasks (Table~\ref{tab:main}). Figure~\ref{fig:ceiling} shows where individual endpoints fall relative to their attainable-correlation estimates.

\begin{table}[htbp]
\centering\small
\caption{CogLLM (seed 2718) on the development set.}
\label{tab:main}
\begin{tabular}{@{}lrrr@{}}
\toprule
Tier & Kinds counted & Mean reachable correlation & Mean share reached \\
\midrule
Readers agree & 13 & 0.951 & 0.755 \\
Clean average & 9 & 0.920 & 0.651 \\
Half noise & 8 & 0.793 & 0.397 \\
Mostly noise & 13 & 0.597 & 0.379 \\
\bottomrule
\end{tabular}
\end{table}

Among the high-agreement endpoints, the model comes closest to the estimated ceiling on the position of the first backward keypress. It reaches about half the ceiling for judging whether a story fits a word's meaning.

Table~\ref{tab:examples} illustrates the range of forecasts with word difficulty from CWI, first report and timing from Frick, and passage ease from CLEAR. These English-study endpoints meet the agreement or reliability rule and reach at least half the estimated ceiling. First keypress readback also met these criteria but predicted differences between text versions poorly (Section~\ref{sec:versions}).

\begin{table}[htbp]
\centering\small
\caption{Development-set Pearson correlations for five English-study endpoints.}
\label{tab:examples}
\begin{tabularx}{\linewidth}{@{}Yrrrr@{}}
\toprule
Reaction & Development units & Families & Correlation & Reachable \\
\midrule
Native readers mark a word as hard & 1,548 words & 7 & 0.703 & 0.934 \\
Non-native readers mark a word as hard & 1,548 words & 7 & 0.695 & 0.926 \\
First report of a clash & 118 sentences & 4 & 0.610 & 0.968 \\
Time to read and judge & 118 sentences & 4 & 0.740 & 0.949 \\
Text ease & 204 texts & 200 & 0.706 & 0.850 \\
\bottomrule
\end{tabularx}
\end{table}

\subsection{Matched lexical and surprisal baselines}
\label{sec:matched-baselines}

Word length and frequency predict fixation and reading times~\citep{kliegl2004}. The lexical baseline uses both and includes prefix length to capture where the response occurs. Surprisal, the negative log probability of a word given its context, predicts reading time in eye tracking and self-paced reading~\citep{smithlevy2013,shain2024logarithmic}. The surprisal-only baseline uses the language model's probabilities as its sole input. Combining lexical features and surprisal tests whether contextual predictability adds to length and frequency, as in reading-time models~\citep{wilcox2020predictive}. We use these predictors as common controls across response types. Their value for judgments and other responses is an empirical question here.

The \textbf{Full feature refit} uses lexical features, surprisal and CogLLM's frozen four-depth projection. We refit the response-specific heads for all six feature sets. A minus sign lists an input removed from the full set. \textbf{CogLLM (original heads)} uses the original jointly trained heads and provides a separate model reference on the same development observations.

The lexical features use prefix word count, local and prefix-level word length, and Zipf frequencies from the wordfreq 3.1.1 large word lists.\footnote{\url{https://pypi.org/project/wordfreq/3.1.1/}} The surprisal features use the prefix mean per token, the last visible word, and the mean of the preceding two words. Surprisal and the four-depth states come from the same FP32 Qwen checkpoint and use the same reading stops. All refits use the original fitting families, choose ridge strength on the original validation families, and retain each endpoint's registered likelihood. Continuous outcome scaling follows the registered procedure and uses the non-development families.

The comparison covers 12 of the 13 high-agreement development endpoints and two clean-average endpoints, CLEAR passage ease and Frick reading-and-judgment time. We restrict the comparison to English, German, and Dutch, for which we verified lexical tokenization. We report paired intervals from material-family resampling.

\begin{figure}[htbp]
\centering
\includegraphics[width=\linewidth]{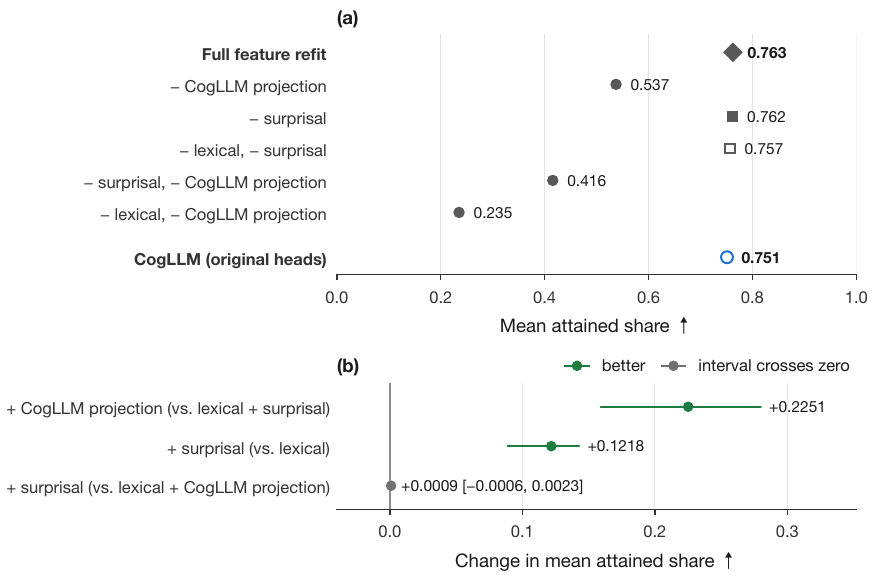}
\caption{\textbf{The projection improves the matched lexical and surprisal readout.} (a) Mean attained share on 12 high-agreement development endpoints. Minus signs mark inputs omitted before refitting the heads. (b) Paired changes for each feature added to the named comparator, with 95\% material-family bootstrap intervals.}
\label{fig:matched-baselines}
\end{figure}

On the 12 high-agreement endpoints, adding the learned projection to lexical and surprisal predictors increased the mean attained share from 0.537 to 0.763, a difference of 0.225 (95\% interval [0.159, 0.280]). Mean raw Pearson $r$ increased from 0.510 to 0.726 (Figure~\ref{fig:matched-baselines} and Table~\ref{tab:matched-baselines}). Nine endpoints had lower negative log likelihood, with five paired intervals entirely below zero. The two Yadav sentence-difficulty endpoints had lower point estimates of attained share after adding the projection, with both intervals spanning zero. Adding surprisal to lexical predictors alone improved the mean attained share by 0.122 [0.089, 0.143]. Adding it when the projection was already present changed the mean by 0.0009 [$-0.0006$, 0.0023]. These comparisons concern the specified surprisal features and the learned reader projection.

\begin{table}[htbp]
\centering\small
\caption{\textbf{The full feature refit has the highest mean scores.} Minus signs mark inputs omitted from the full feature refit before the heads are refitted. Share is the mean endpoint-level $r/\sqrt{R}$.}
\label{tab:matched-baselines}
\begin{pvtable}[align=r,fill=chip,underline-second=true]{@{}L{5.9cm}rrrr@{}}
\toprule
& \multicolumn{2}{c}{High agreement (12)} & \multicolumn{2}{c}{Clean average (2)} \\
\cmidrule(lr){2-3}\cmidrule(lr){4-5}
Readout & Pearson $r$ \pvup & Share \pvup & Pearson $r$ \pvup & Share \pvup \\
\midrule
\textbf{Full feature refit} & 0.726 & 0.763 & 0.727 & 0.809 \\
$-$ CogLLM projection & 0.510 & 0.537 & 0.464 & 0.528 \\
$-$ surprisal & 0.725 & 0.762 & 0.724 & 0.806 \\
$-$ lexical, $-$ surprisal & 0.721 & 0.757 & 0.717 & 0.798 \\
$-$ surprisal, $-$ CogLLM projection & 0.392 & 0.416 & 0.449 & 0.513 \\
$-$ lexical, $-$ CogLLM projection & 0.224 & 0.235 & 0.214 & 0.229 \\
\addlinespace
\pvours CogLLM (original heads) & 0.715 & 0.751 & 0.723 & 0.805 \\
\bottomrule
\end{pvtable}
\pvkey[best={Highest point estimate},second={Second-highest point estimate}]
\end{table}

For the two clean-average endpoints, the projection increased the attained share from 0.747 to 0.831 for CLEAR ease and from 0.309 to 0.787 for Frick reading-and-judgment time. Negative log likelihood changed by $+0.023$ [$-0.123$, $+0.201$] and $-0.040$ [$-0.068$, $-0.012$] nats per response, respectively.

Validation selected a boundary penalty in 57 of the 84 refits. We ran a sensitivity check extending the original ridge grid from 0.001--1 to 0.0001--10. The high-agreement projection gain was 0.229 [0.165, 0.282], and the added-surprisal change with the projection present was 0.0012 [$-0.0002$, 0.0026]. Forty refits selected the wider grid's boundaries. The conclusions held over the two tested penalty ranges.

\subsection{Reliability sensitivity}
\label{sec:reliability-audit}

The endpoint audit records the number of readers, response coding, variance source and coverage of reader identifiers. The grouped and reader split-half estimates were within 0.05 on 48 of 51 usable records when both estimates used the units represented in both halves. We also replaced each unit's within-unit variance with the pooled within-endpoint variance, keeping its reader count. On the 13 high-agreement development endpoints, CogLLM's mean ceiling-normalized correlation was 0.755 under the registered estimator and 0.758 with pooled variance. Reassigning tiers under pooled variance left 12 eligible high-agreement endpoints and a mean of 0.755. The corresponding four-depth advantage over the final-layer reader was 0.117, 0.118 and 0.122 in the fixed development split for seed 2718. TextComplexityDE understandability moved from high agreement to clean average, and one Czech question moved from mostly noise to half noise. We also estimated reliability for ordinal responses using cumulative category indicators.

Table~\ref{tab:contrast-reliability} estimates reliability of \emph{differences across matched versions}. Each condition contributes at least five readers per pair. The estimate divides the covariance between reader-half contrasts by the variance of all-reader contrasts. The intervals resample material families with the observed readers held fixed and retain negative estimates. Frick's mean marginal effect was 46.5 percentage points (95\% reader-and-family interval [35.7, 57.0]). Its family-effect reliability estimate was 0.82, compared with 0.43 and 0.13 for the two sets of keypress readback contrasts. The readback results apply to the stated position-matching rules.

\begin{table}[htbp]
\centering\small
\caption{Reader split-half reliability of matched version contrasts, with 95\% family-bootstrap intervals.}
\label{tab:contrast-reliability}
\begin{tabularx}{\linewidth}{@{}Yrrr@{}}
\toprule
Comparison & Families & Pairs & Estimate [95\% interval] \\
\midrule
Frick target, all trials & 16 & 16 & 0.82 [0.46, 0.91] \\
Frick target, readers still at risk & 16 & 16 & 0.83 [0.25, 0.92] \\
Context readback, critical and following regions & 36 & 216 & 0.43 [0.27, 0.54] \\
First keypress readback, equal-length regions & 66 & 753 & 0.13 [$-0.02$, 0.24] \\
\bottomrule
\end{tabularx}
\end{table}

\subsection{Following what each study changed}
\label{sec:versions}

Positions within a text can differ even when an experimental manipulation has little effect. To test sensitivity to the manipulation, we correlate the model and reader differences between versions at matching positions. In Frick, an earlier sentence changes whether the same later target sentence conflicts with the story. We distinguish the changed context from the later target at which readers can first report the conflict.

\begin{table}[htbp]
\centering\small
\caption{Development-set Pearson correlations by fitting seed. Frick uses conditional first-report probabilities.}
\label{tab:versions}
\begin{tabularx}{\linewidth}{@{}Yrrrrr@{}}
\toprule
& & \multicolumn{2}{c}{Version differences} & \multicolumn{2}{c}{Overall} \\
\cmidrule(lr){3-4}\cmidrule(lr){5-6}
Response & Pairs & 1729 & 2718 & 1729 & 2718 \\
\midrule
First look-back after changing earlier context & 1,072 & $-0.005$ & $-0.020$ & 0.961 & 0.954 \\
First look-back & 113 & 0.071 & 0.033 & 0.856 & 0.871 \\
First report of a clash & 59 & 0.611 & 0.654 & 0.551 & 0.610 \\
\bottomrule
\end{tabularx}
\end{table}

The two first-readback endpoints record keypresses in bidirectional self-paced reading. Across both seeds, overall correlations range from 0.856 to 0.961 and version-difference correlations from $-0.020$ to 0.071 (Table~\ref{tab:versions}). Frick's first-report probabilities follow some version differences. At the sentences with the largest observed differences in three development stories, 44\% to 57\% of readers still at risk first reported a conflict under the inconsistent condition. CogLLM assigned those sentences 12\%, 28\%, and 2\%.

\subsection{Calibrating Frick's first-report probabilities}
\label{sec:frick-calibration}

We fitted an intercept and a positive slope to the log odds of each sentence's conditional first-report probability. The loss uses the full first-report path, which includes the possibility of no report. The primary effect is the inconsistent-minus-consistent difference in the probability of first reporting at the designated target, among all trials. We evaluate the mean absolute error (MAE) of this difference with equal weight per story family. Lower MAE indicates closer effect magnitudes. Uncertainty intervals resample readers and story families together, conditional on the fitted predictions.

We calibrated CogLLM's original first-report predictions on four Frick families excluded from all model fitting and checkpoint selection, then evaluated the calibration on four separate development families from the same experiment. The mean observed effect on the evaluation families was 36.6 percentage points. Calibration moved the model's mean effect from 7.7 to 21.9 points and reduced MAE from 28.9 to 25.4 points. The paired MAE change was $-3.4$ points (95\% interval [$-13.8$, $+10.3$]). The full-path negative log likelihood increased from 1.218 to 1.239 nats per trial, a change of $+0.020$ ([$-0.129$, $+0.146$]). The four evaluation families leave both differences uncertain.

We also used nested material-family cross-fitting on 16 Frick families, refitting the four-depth reader architecture using Frick responses alone. Across two seeds, the uncalibrated MAE was 26.8 and 26.3 percentage points. Affine calibration gave 27.5 and 27.6, and adding a paired target-effect term gave 26.8 and 26.9. For both calibration variants, the paired MAE intervals relative to the uncalibrated arm contained zero. The context control changes only the auxiliary earlier states, using position-matched states from other stories while keeping the current-stop representation of the true text. Using genuine earlier states instead changed MAE by $+1.37$ [$-5.58$, $+7.41$] and $+0.63$ [$-6.23$, $+7.07$] percentage points. Relative to the uncalibrated arm, adding genuine context increased path negative log likelihood by 0.577 and 0.533 nats per trial, with both intervals above zero.

\subsection{Test studies}
\label{sec:holdouts}

We fixed the scoring rules and source readouts for the four original external tests before scoring the held-out responses. The two SAP tests share a stimulus set. The self-paced reading readout uses the earlier-context study's reading times, and the eye-movement readout uses OneStop. Anglin uses Rodger's paired ratings, and MECO uses OneStop first-reading accuracy (Table~\ref{tab:holdouts}).

\begin{table}[htbp]
\centering\small
\caption{Original external tests. SAP magnitudes are percentages of the observed effects. MECO reports negative log likelihood in nats per answer.}
\label{tab:holdouts}
\begin{tabularx}{\linewidth}{@{}L{2.85cm}Yrr@{}}
\toprule
Study & Outcome & Signs matched & Magnitude or fit \\
\midrule
SAP self-paced reading & Word reading time & 6/9 & 6--22\% \\
SAP eye movements & Regression and fixation measures & 4/4 & 2--10\% \\
Anglin & Belief change & 3/6 & 0/6 within $\pm0.5$ points \\
MECO & Correct answers & --- & 0.490 vs.\ 0.482 \\
\bottomrule
\end{tabularx}
\end{table}

The SAP effect is the ambiguous condition minus the plain one. The self-paced test covers the disambiguating word and the next two words in three constructions, with signs matching at one of the three disambiguating words. Its magnitude range covers positions with matching signs. The eye-tracking test covers the probability of looking back and three fixation times. The eye-movement comparator uses word length, a predictor of fixation time~\citep{kliegl2004}, and within-passage word position. The eye-movement readouts beat this comparator on three of four held-out OneStop measures and lost to it on all three SAP timing measures. The comparison leaves the effects of stimuli, task and reader population unresolved.

Anglin measures changes in belief from before to after each of the first two pieces of evidence. It failed the prespecified magnitude rule. Rodger's source rating head had only one development family, and transfer required mapping from its original rating scale. MECO evaluated one probability per passage, averaged across questions and readers. The constant comparator predicts the OneStop correct-answer rate for every passage. The difference in negative log likelihood was $+0.008$ [$-0.005$, $+0.024$] nats per answer.

For a follow-up test, we used independent sentence-by-sentence reading times from \citet{yao2026rightfrontier}. The 62 retained readers contributed 1,828 observations across 30 material families whose recorded displays varied verb type and discourse relation independently and kept the target sentence identical across versions. We fitted the readouts on Frick reading-and-judgment times and sealed the predictions before accessing individual durations in the test study. For the interaction in mean log time at the target sentence, the CogLLM readout fitted to Frick version differences had the lowest point MAE (0.153 versus 0.166 for predicting zero interaction). The difference was $-0.013$ log-time units (95\% reader-and-family bootstrap interval [$-0.025$, $+0.015$]). The three paired comparisons with CogLLM's original timing head and the unpaired and paired lexical-plus-surprisal readouts also had intervals that included zero.

\subsection{Ablations}
\label{sec:ablation}

In each ablation we changed one part and trained on the same data. Table~\ref{tab:arms} averages both seeds for the four-layer arms and the last-layer arm with word features. The last-layer arm without word features uses one seed. CogLLM attains 0.729 and 0.755 in the high-agreement tier for seeds 1729 and 2718, respectively. Table~\ref{tab:ablation} compares fits within seed.

\begin{table}[htbp]
\centering\small
\caption{\textbf{The four-layer variants have the highest point estimates in all four tiers.} Mean attained share by development tier.}
\label{tab:arms}
\setlength{\tabcolsep}{5pt}
\begin{pvtable}[align=r,fill=chip,underline-second=true]{@{}lrrrr@{}}
\toprule
Model & Readers agree \pvup & Clean average \pvup & Half noise \pvup & Mostly noise \pvup \\
\midrule
\pvours CogLLM (four layers) & 0.742 & 0.647 & 0.433 & 0.342 \\
Four layers + word features & 0.734 & 0.649 & 0.484 & 0.383 \\
Last layer only & 0.635 & 0.497 & 0.375 & 0.292 \\
Last layer + word features & 0.657 & 0.533 & 0.391 & 0.325 \\
\bottomrule
\end{pvtable}
\pvkey[best={Highest point estimate},second={Second-highest point estimate}]
\end{table}

\begin{table}[htbp]
\centering\small
\caption{Attained-share differences on high-agreement endpoints, with 95\% intervals.}
\label{tab:ablation}
\begin{pvtable}[ranks=0,fill=none]{@{}L{\dimexpr\linewidth-8.8cm-4\tabcolsep\relax}*{2}{>{\raggedleft\arraybackslash}p{4.4cm}}@{}}
\toprule
Variant & Seed 1729 & Seed 2718 \\
\midrule
\multicolumn{3}{@{}l}{\textit{Variant minus CogLLM's four-layer fit}} \\
Last layer only & $-0.094$ [$-0.136$, $-0.053$] & $-0.117$ [$-0.158$, $-0.075$] \\
Last layer only, five-fold cross-fit & $-0.105$ [$-0.133$, $-0.077$] & $-0.103$ [$-0.129$, $-0.074$] \\
Adding surprisal and within-word token features & $+0.001$ [$-0.012$, $+0.013$] & $-0.016$ [$-0.027$, $-0.001$] \\
Rank-8 LoRA~\citep{hu2022lora} on the language model & $+0.004$ [$-0.002$, $+0.009$] & \pvna \\
\addlinespace
\multicolumn{3}{@{}l}{\textit{Last layer, five-fold cross-fit}} \\
Source-specific minus shared projection & $+0.014$ [$-0.005$, $+0.034$] & \pvna \\
Reliability weights minus equal weights & $-0.005$ [$-0.016$, $+0.006$] & \pvna \\
\bottomrule
\end{pvtable}
\pvkey[missing={This seed was not run}]
\end{table}

\begin{table}[htbp]
\centering\small
\caption{Four-depth and final-layer scores. The full-data correlation ranges cover the available seeds and both CWI reader groups.}
\label{tab:layers}
\begin{tabularx}{\linewidth}{@{}Yrr@{}}
\toprule
Measure & Last layer & Four layers \\
\midrule
Attained share at one eighth, seed 1729 & 0.262 & 0.536 \\
Attained share at one eighth, seed 2718 & 0.246 & 0.515 \\
\addlinespace
CWI word difficulty, full-data $r$ & 0.521--0.557 & 0.670--0.703 \\
AmbiStory word sense, full-data $r$ & 0.259 & 0.404--0.436 \\
\bottomrule
\end{tabularx}
\end{table}

\textbf{Four layers or one.} With only the last layer, the model loses about a tenth of the way to the limit, and both seeds show it. Our split tests each family only once, so we also tried a second way. We cut the families into five parts and let a model trained on four of them guess the fifth. The loss stays the same.

\begin{figure}[htbp]
\centering
\includegraphics[width=\linewidth]{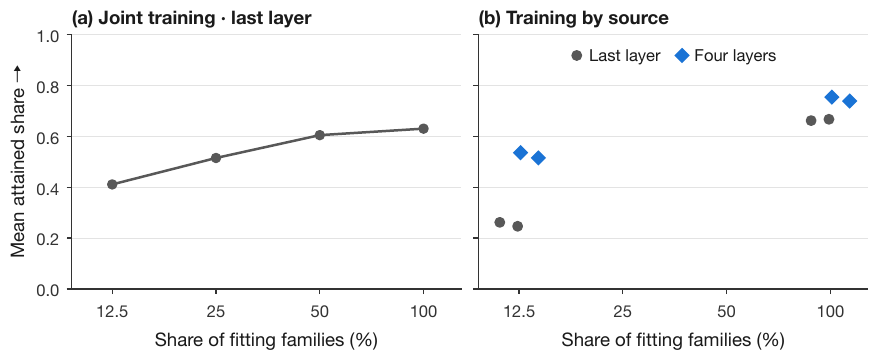}
\caption{\textbf{The final doubling gives a smaller, uncertain gain.} Attained share on 13 high-agreement endpoints. (a) Joint last-layer fits, one seed. The final gain is 0.026 (paired 95\% family-bootstrap interval [$-0.002$, $0.059$]). (b) Matched source-only fits at one eighth and full data, with individual points for seeds 1729 and 2718. Four-depth fits have two measured fractions.}
\label{fig:learning-curve}
\end{figure}

The joint last-layer fit improved from 0.411 with one eighth of the fitting families to 0.630 with all of them (Figure~\ref{fig:learning-curve}a). Successive doublings gave smaller point gains, and the interval for the last gain includes zero. The full-data training correlation averaged about 0.78. In this sweep, CWI stayed near $r=0.48$ from one quarter of the data onward, against an attainable correlation of about 0.93. In separate source-only fits on three CWI families, four depths reached $r=0.60$--0.64. The matched depth comparison in Figure~\ref{fig:learning-curve}b uses source-only fits. Table~\ref{tab:layers} lists the low-data scores by seed and the full-data CWI and AmbiStory correlations from the architecture ablations.

\textbf{Word features.} We also told the model how surprising each word is, and what its pieces look like on average. This did not help. These hints come from the same language model that the reader already looks at. So the reader may have had them all along.

\textbf{Letting the language model learn.} We also tried letting a small part of the language model learn along with our model. It made no clear difference, less than the gap between our two random starts. But it was slow. One run took 84 minutes, while a run with the language model fixed takes five to seven. So we keep the language model fixed.

\textbf{Sharing and counting.} We tried two more changes. What if each study had its own projection and shared nothing? And what if every kind of reaction counted the same, whether people agreed on it or not? We tried both with only the last layer, and neither made a clear difference. So we keep one shared vector, and one model can do every job. We come back to sharing below.

\textbf{A projection from text alone.} We built two fixed last-layer projections from text and trained only their response heads. PCA kept the 64 directions of highest variance, accounting for more than half of the hidden-state variance. LeJEPA~\citep{balestriero2025lejepa} learned to predict a later projection from earlier words. Both reached about 0.44 on the high-agreement tier, compared with about 0.66 for a last-layer projection trained on reader responses.

\subsection{Training on many studies together}
\label{sec:joint}

You might think that learning from many studies at once helps the small ones. They could borrow what the model learns from the others. We tested this on 12 studies. For each one, we kept either an eighth or all of its training data, and trained in three ways. \emph{Alone} uses only this study. \emph{Together} adds the other 23. \emph{Half} also trains together, but lets this study make up half of what the model learns from. This last way shows if a study is held back because it is only one of many. So does it help? Only a little, and too little to be sure of, as Table~\ref{tab:sharing} shows. With all the data, learning together costs almost nothing, and giving a study more weight wins nothing back. So our model can learn from every study at once, and it pays almost nothing for it.

\begin{table}[htbp]
\centering\small
\caption{Effects of joint training on the high-agreement tier, with 95\% family-bootstrap intervals.}
\label{tab:sharing}
\begin{tabular}{@{}llrr@{}}
\toprule
Target data kept & Comparison & Seed 1729 & Seed 2718 \\
\midrule
One eighth & together $-$ alone & $+0.029$ [$-0.001$, $+0.066$] & $+0.027$ [$-0.022$, $+0.058$] \\
All & together $-$ alone & $-0.018$ [$-0.034$, $-0.00025$] & $+0.012$ [$-0.010$, $+0.031$] \\
All & half $-$ together & $+0.015$ [$-0.007$, $+0.036$] & $-0.010$ [$-0.026$, $+0.010$] \\
\bottomrule
\end{tabular}
\end{table}

What the model reads matters far more than who it learns with. Train the model on one eighth of a study's data, with no other study. If it reads four layers, it gets about half of the way. If it reads only the last layer, it gets only a quarter of the way. That gap is about ten times the most that learning together added with the same amount of data. With the last layer, learning together also cost a little, and more weight won it back. With four layers, that cost is gone.

In the clean-average tier, joint training on all the data improves attained share by 0.182 and 0.163 across the two seeds, with both intervals above zero. Giving the target half the loss removes most of that gain. The first-tier rule was fixed before this test, so the clean-average pattern is exploratory. In the full-data last-layer comparison, joint minus source-only training was $-0.043$ and $-0.028$, and giving the target half the loss recovered 0.042 and 0.029. All four intervals excluded zero.

With one eighth of the data, both seeds gain on TextComplexityDE overall complexity and word difficulty and on the two Yadav sentence difficulty ratings. With four layers, the model already finds hard words on its own from three CWI families. At full data, CWI is the only source that loses with joint training in both seeds and recovers when it receives half the loss.

\subsection{Which predictions transfer between studies?}

\begin{figure}[!htbp]
\centering
\includegraphics[width=\linewidth]{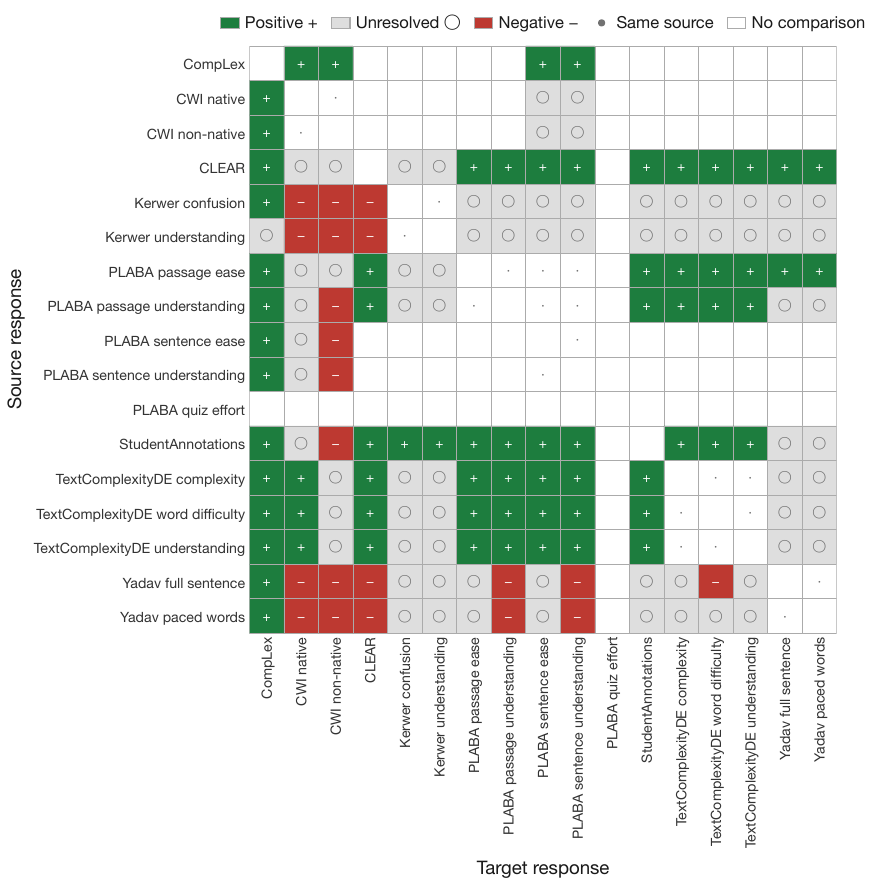}
\caption{\textbf{Transfer depends on which response supplies the forecast.} The matrix includes 165 cross-source comparisons. A comparison is positive or negative when both seeds' intervals lie on that side of zero.}
\label{fig:transfer}
\end{figure}

Joint training changed average performance little. To locate where predictions carry over, we train a model for each source and test transfer in each direction. The compared studies used different materials, so we evaluate the forecasts on each target study's texts and readers. Figure~\ref{fig:transfer} shows transfer by source and target.

\textbf{Can one study's projection serve another?} Mostly not. We took the projection learned from one study, kept it fixed, and trained only the heads of another study on top of it. In most pairs, 142 out of 181, this did worse than the text-only projection that keeps the 64 directions of most change. Some help does pass between studies that rate how hard a text is. Take one German study. Its own projection does better than the text-only one, and a borrowed projection gets back up to two fifths of that gain. It does this when it borrows from another study that also rates texts.

\textbf{Do difficulty predictions carry over?} We oriented ratings so that a higher number always meant greater difficulty. Then we applied each source model to other studies' texts and compared the forecasts with the target readers' ratings. Among 165 cross-source comparisons, 71 were positive, 21 negative and 73 unresolved (Table~\ref{tab:agree}).

\begin{table}[!htbp]
\centering\small
\caption{Counts of directed difficulty comparisons by sign across both seeds.}
\label{tab:agree}
\begin{tabular}{@{}lrrr@{}}
\toprule
Directed comparisons & Positive & Unresolved & Negative \\
\midrule
Between different sources & 71 & 73 & 21 \\
Within the same source (reference) & 20 & 0 & 0 \\
\bottomrule
\end{tabular}
\end{table}

The strongest associations are among CLEAR, PLABA-EVAL, StudentAnnotations and TextComplexityDE. For example, TextComplexityDE's word-difficulty model predicts PLABA-EVAL's passage ease at about 0.92 and 0.85 of the attainable correlation. Seventeen of the 21 negative comparisons come from Yadav (17 fitting families) and Kerwer (30 fitting rows). Yadav's full-sentence fit predicts CLEAR at about $-0.12$ and $-0.10$ across the two seeds. CLEAR predicts Yadav at about $+0.25$ and $+0.22$.

%======================================================================
\section{Discussion}
\label{sec:discussion}

\paragraph{What the scores mean.}
Ceiling-normalized correlation measures linear correspondence to the group means relative to an estimate of sampling reliability. Rescaling a forecast can leave that score unchanged while moving predicted effect magnitudes substantially. The near-zero version-difference correlations for keypress readback and the attenuated SAP effects illustrate two distinct ways a group-level forecast can fail on an intervention.

\paragraph{What the model needs to read.}
The four-depth readout improved the high-agreement score by about a tenth of the attainable correlation relative to the final-layer readout. The last-layer learning curve flattened on difficult-word marking, and fixed PCA and LeJEPA projections performed worse than a supervised projection in the tested last-layer setup. These comparisons identify effective inputs and training choices for the tested readouts. They leave the contribution of individual depths and the effect of supervised fine-tuning after text-only initialization open.

\paragraph{What transfers between studies.}
Reversing a transfer comparison changes the source head and the target materials, instructions and readers together. The asymmetry motivates a matched test with the same texts and readers under different instructions.

%======================================================================
\section{Limitations and Future Work}
\label{sec:limits}

\paragraph{Who the reader is.}
Readers are not all alike. A statistician sees a wrong test at once, while most other readers would never notice it. Yet our model does not know who is reading. It marks hard words for native and non-native readers, and for everything else it guesses the average reader. We looked at the studies that record who the readers were. One of them, PoTeC~\citep{jakobi2025potec}, had students read textbook passages from their own field or another one. Mostly, background makes a whole group react a bit more or a bit less. Only on PoTeC's questions about the passages did it change from text to text, in a way that held for new readers. To learn this, we need studies where people with different backgrounds read the same texts, with enough people in each group.

\paragraph{How big the effects are.}
The held-out evidence on effect magnitude concerns the specific responses and materials tested here. The Right Frontier follow-up tests sentence duration under an earlier discourse edit. Independent tests of first-report probability and other responses need version pairs measured on their own scales.

\paragraph{Texts, instructions and readers.}
The training sources use distinct materials, so their differences combine the effects of stimuli, instructions, and reader groups. The two external SAP assays share texts and change the measurement paradigm. A matched study that crosses texts and instructions while measuring the same response would help identify the separate contributions.

\paragraph{Languages.}
Most readers in the training sources read English. The study includes some German and Dutch difficulty comparisons and an external Traditional Chinese comprehension test. Each result applies to its measured task and materials.

%======================================================================
\section{Conclusion}
\label{sec:conclusion}

CogLLM brings different reading studies into one prediction and evaluation framework. It preserves the original response scales and uses the reliability of each group average to interpret prediction scores. Its projection improves average performance over matched lexical and surprisal predictors on the high-agreement development subset. Estimates of how much a text edit changes the response remain uncertain in the external reading-time test.

\setlength{\bibsep}{4.5pt plus 1pt minus 1pt}
\bibliographystyle{unsrtnat}
\bibliography{refs}

\end{document}